\documentclass[10pt,twocolumn,letterpaper]{article}
\usepackage{arxiv}
\usepackage[hyphens]{url}
\usepackage{graphicx}
\usepackage{natbib}
\usepackage{amsmath,amssymb}
\usepackage{booktabs}
\usepackage[table]{xcolor}
\usepackage{pifont}
\usepackage{microtype}
\usepackage[hidelinks]{hyperref}
\hypersetup{pdftitle={WaveFit: Wave-Aware Split Selection for INT4 KV-Cache Decode Attention},pdfauthor={Hung-Wei Lai, Chih-Chung Hsu}}
\graphicspath{{figs/}}

\newcommand{\cmark}{\ding{51}}
\newcommand{\xmark}{\ding{55}}
\newcommand{\pmark}{$\triangle$}
\definecolor{oursbg}{HTML}{EFF2F5}
\makeatletter
\newcommand{\wavefitband}{\leavevmode\rlap{\textcolor{oursbg}{%
  \rule[-\dp\@arstrutbox]{\columnwidth}{\dimexpr\ht\@arstrutbox+\dp\@arstrutbox\relax}}}}
\makeatother
\title{WaveFit: Wave-Aware Split Selection\\ for INT4 KV-Cache Decode Attention}
\renewcommand{\shorttitle}{WaveFit: Wave-Aware Split Selection for INT4 KV-Cache Decode Attention}
\author{Hung-Wei Lai \quad Chih-Chung Hsu}
\affiliations{National Yang Ming Chiao Tung University \quad
\texttt{hungwei.ai15@nycu.edu.tw} \quad \texttt{chihchung@nycu.edu.tw}}

\begin{document}
\maketitle

\begin{abstract}
Quantizing the key-value (KV) cache to 4 bits substantially reduces memory traffic during large language model decoding. However, the resulting speedup depends on how the GPU distributes work across sequences. In large batches with mixed sequence lengths, existing attention kernels often restrict thread blocks to a single execution wave. This limits the parallelism available to long sequences and leaves much of the GPU idle once shorter sequences finish. We present WaveFit, an INT4 decode attention kernel that adapts parallelism to the sequence lengths in each batch. \mbox{WaveFit} uses smaller thread blocks to double the number of blocks that can execute concurrently on an NVIDIA H200. Its \emph{wave-aware split selection} assigns more blocks to longer sequences and predicts when the additional parallelism outweighs the cost of extra execution waves and reductions. Across 94 large mixed-length batches, WaveFit achieves a median kernel speedup of $2.87\times$ over FOSCAR. Median effective KV bandwidth rises from 1.56 to 3.89\,TB/s. Ablation experiments show that wave-aware split selection contributes most of the performance gain, raising the cumulative speedup from $1.10\times$ with the kernel alone to $2.62\times$. In vLLM, WaveFit delivers $1.65$--$1.85\times$ the throughput of FOSCAR when long contexts fill the KV cache.
\end{abstract}

\section{Introduction}\label{sec:intro}

\begin{figure}[t]
\centering
\includegraphics[width=\columnwidth]{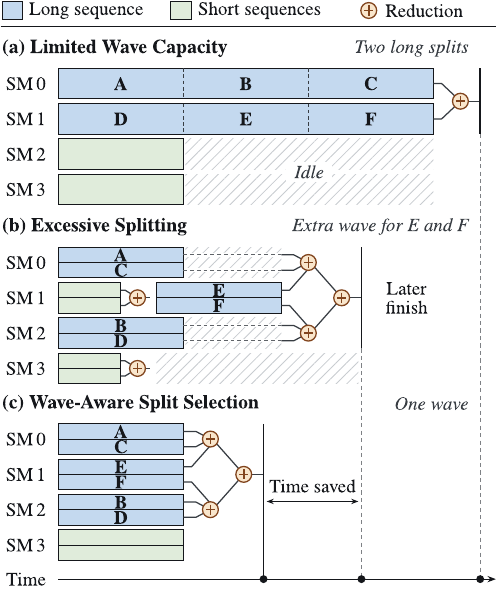}
\caption{Smaller Thread Blocks and Wave-Aware Split Selection. (a) Two thread blocks read A--C and D--F, four pages per letter. (b) Splitting both short sequences delays E and F. (c) All six parts of the long sequence start together.}
\label{fig:teaser}
\end{figure}

At each decode step, attention reads the KV cache for all preceding tokens~\citep{kwon2023efficient}. For a 128K-token sequence in Qwen2.5-7B~\citep{qwen2024base}, that amounts to 7\,GiB in BF16 for every new token. These reads can dominate attention latency for long contexts.
Quantizing the cache from 16 to 4 bits reduces the data transferred at every step~\citep{liu2024kivi,hooper2024kvquant}. At equal bandwidth, FOSCAR's INT4 format~\citep{zhuang2026foscar} would speed up KV reads by more than $3\times$, even with metadata. Yet on 94 large mixed-length batches on an H200, FOSCAR achieves a median speedup of only $1.46\times$ over \mbox{FlashAttention-3} (FA3) in BF16~\citep{shah2024flashattention}.

Unpacking 4-bit values and applying their scales and offsets can consume some of the time saved on reads. FOSCAR reduces this overhead by folding scales and offsets into other operands or partial products~\citep{zhuang2026foscar}. Even so, FOSCAR processes fewer KV bytes per second than FA3~BF16.
Uneven work across sequences can limit bandwidth. In Figure~\ref{fig:teaser}a, two of four streaming multiprocessors (SMs) sit idle once the short sequences finish. The other two SMs must finish reading the long sequence and may issue too few concurrent reads to keep the memory system busy.

Dividing the long sequence into more \emph{splits} lets more SMs read it in parallel. Each split needs one thread block (CTA) per KV head~\citep{foscar2026code}. Many kernels target one \emph{wave} of concurrent CTAs. In large batches, assigning one split to each sequence leaves little room to split the longest ones.
At batch size 32 with eight KV heads, FOSCAR's fastest measured split assignment gives a median $1.97\times$ speedup over its default on the same kernel.

WaveFit's FP16 kernel uses smaller thread blocks to double wave capacity from 264 to 528 CTAs on the H200. In our example, each SM can now run two CTAs at once.
In Figure~\ref{fig:teaser}b, splitting both short sequences pushes E and F into a second wave and adds two reductions. WaveFit's \emph{wave-aware split selection} uses a time model to weigh these costs against the benefit of shorter splits. In Figure~\ref{fig:teaser}c, it splits only the long sequence, letting all six parts start together.

On the 94 mixed-length batches, WaveFit achieves a median $2.87\times$ speedup over FOSCAR. Median effective KV bandwidth rises from 1.56\,TB/s for FOSCAR to 3.89\,TB/s for WaveFit. In vLLM, WaveFit generates $1.65$--$1.85\times$ as many tokens per second as FOSCAR when long contexts fill the cache. On all 94 mixed-length batches, WaveFit has lower relative $L_2$ error against FP64 attention than Zhang FP4's fastest mode.

Our contributions are as follows.
\begin{itemize}
\item \textbf{Wave-Aware Split Selection.} WaveFit uses a time model to select split counts across wave budgets, accounting for CTA execution and reduction costs.
\item \textbf{Smaller Thread Blocks.} WaveFit combines loads and computation in one warpgroup to double wave capacity on the H200. It can also merge partial outputs in place to save a kernel launch.
\item \textbf{Limits of One-Wave Scheduling.} We derive the maximum number of splits available to the longest sequence in one wave. At batch size 32, FOSCAR allows at most two splits on Llama with eight KV heads but 35 on Qwen with four KV heads (Figure~\ref{fig:breakdown}b).

\end{itemize}

\section{Related Work}\label{sec:related}

\paragraph{KV-Cache Quantization.} KIVI quantizes keys per channel and values per token~\citep{liu2024kivi}. Other methods change quantization levels, vary precision by layer, or rotate the data~\citep{hooper2024kvquant,li2025kvtuner,jia2026sawint4,zhou2026oscar}. NVFP4 uses four-bit floating point~\citep{alvarez2025nvfp4}. WaveFit retains KIVI's quantization axes.

\paragraph{Low-Bit Decode Attention Kernels.} Conversion can offset the savings from reading fewer bytes. QServe reduces conversion overhead~\citep{lin2025qserve}, BitDecoding overlaps it with matrix products~\citep{du2026bitdecoding}, and FOSCAR uses affine folding to apply scales and offsets to other operands or outputs~\citep{zhuang2026foscar}. Other kernels use INT8 tensor cores for both products~\citep{kang2025turboattention,park2026kv4rl}.
On Hopper, FOSCAR~\citep{zhuang2026foscar} uses one warpgroup for loads and two for computation. WaveFit combines both tasks in one warpgroup so more splits can run concurrently.

\paragraph{Split-KV Scheduling.} Flash-Decoding partitions the KV cache and uses log-sum-exp statistics to merge partial outputs~\citep{dao2023flash}. A shared maximum reduces synchronization~\citep{hong2024flashdecoding}. LeanAttention~\citep{sanovar2025leanattention} adapts Stream-K~\citep{osama2023stream} to distribute attention tiles evenly across a fixed set of CTAs, and FServe balances mixed-length decoding across SMs~\citep{baek2026fserve}.
BitDecoding allows multiple waves but uses uniform split counts~\citep{bitdecoding2026code}. Zhang FP4~\citep{zhang2026fast} sets the split count from the batch size and number of KV heads. The implementations of FA3, FlashInfer NVFP4 and FOSCAR compared here can assign more splits to longer sequences but target roughly one wave~\citep{dao2026flashattentioncode,flashinfer2026code,foscar2026code}. WaveFit can launch extra waves to give long sequences more splits (Table~\ref{tab:cap}).

\begin{table}[!t]
\centering\small
\setlength{\tabcolsep}{1.6pt}
\newcommand{\performanceRows}{%
FA3 BF16 & \cmark & \xmark & \xmark & 2.97$\times$ & 3.90$\times$ \\
FA3 FP8 & \cmark & \xmark & \xmark & 2.41$\times$ & 3.48$\times$ \\
FlashInfer NVFP4 & \cmark & \xmark & \xmark & 4.14$\times$ & 11.75$\times$ \\
XQA FP8 & \xmark & \xmark & \xmark & 1.93$\times$ & 6.00$\times$ \\
Zhang FP4 & \xmark & \xmark & \xmark & 1.12$\times$ & 2.43$\times$ \\
FOSCAR INT4 & \cmark & \xmark & \pmark & 1.42$\times$ & 2.87$\times$ \\
\midrule
\wavefitband\textbf{WaveFit INT4} & \cmark & \cmark & \cmark & \textbf{1.00}$\times$ & \textbf{1.00}$\times$ \\
}
\renewcommand{\arraystretch}{1.0}
\begin{tabular*}{\columnwidth}{@{\extracolsep{\fill}}lccccc@{}}
\toprule
& \multicolumn{3}{c}{\textbf{Split selection}} & \multicolumn{2}{c}{\textbf{WaveFit speedup}} \\
\cmidrule(lr){2-4}\cmidrule(l){5-6}
Kernel & Per seq. & Multi-wave & Costs & Equal & Mixed \\
\midrule
\performanceRows
\bottomrule
\end{tabular*}
\caption{Split Selection and WaveFit Speedup on H200.
We report WaveFit's median speedup over each row on 144 equal-length and 94 mixed-length batches. Values above $1\times$ favor WaveFit. Costs indicate whether the kernel models fixed and reduction time. A triangle means only one mode does.}
\label{tab:cap}
\end{table}

\paragraph{Cost Models for GPU Scheduling.} WaveTune models wave boundaries to select tiles for GEMM and attention kernels~\citep{zhang2026wavetune}. PersistentKV uses launch and merge costs to choose a decode schedule~\citep{ahmed2026persistentkv}. KVStripe bounds pages per task and accounts for merge costs~\citep{zhao2026kvstripe}. For context-parallel decode, LiquidCP's MegaDCP chooses split counts per sequence by estimating GPU time for attention and history reduction~\citep{chen2026liquidcp}.
On Hopper, one FOSCAR scheduling mode estimates fixed and reduction costs but does not count waves. Its Blackwell model counts waves but uses one split count for the whole batch~\citep{foscar2026code}. cuDNN and TensorRT-LLM also count waves to choose splits~\citep{nvidia2026cudnnfrontend,nvidia2026trtllmcode}. A split assignment that fits in one wave with smaller CTAs may need two with larger ones. WaveFit models this delay using the wave capacity of its INT4 kernel on a single GPU.

\section{Background and Motivation}\label{sec:bg}

The batch size $B$ is the number of sequences processed together. Sequence $i$ has $L_i$ cached tokens. At each decode step, attention reads $H$ KV heads of dimension $d$ per token in each layer.

\subsection{KV-Cache Size and Effective Bandwidth}\label{sec:bound}

\paragraph{KV-Cache Traffic.} For full pages and $d=128$, each token occupies 512 bytes per KV head in BF16, 152 in FOSCAR and 136 in WaveFit. At equal bandwidth, KV reads speed up by $512/152\approx3.37\times$ and $512/136\approx3.76\times$, respectively. Actual bandwidth can differ across kernels~\citep{williams2009roofline}.

\paragraph{Effective KV Bandwidth.} Let $b$ denote bytes per token per KV head, including quantization metadata. We divide the logical KV-cache size $bH\sum_{i=1}^{B} L_i$ by the measured latency of one decode attention layer. This effective rate counts each cached token once, excluding padding and repeated reads.

On the 94 mixed-length batches, median effective KV bandwidth is 1.56\,TB/s for FOSCAR and 3.55\,TB/s for FA3~BF16. Both conversion and uneven work can contribute to this gap. Section~\ref{sec:where} isolates the effect of split selection by varying only FOSCAR's splits.

\subsection{Wave Capacity and Split Counts}\label{sec:wave}

Under grouped-query attention (GQA), several query heads share a KV head~\citep{ainslie2023gqa}. Each split needs one CTA per KV head~\citep{foscar2026code} to compute a partial output and its log-sum-exp~\citep{dao2023flash}. With eight KV heads, four splits require 32 CTAs. If sequence $i$ has $S_i$ splits, the batch requires $N_{\mathrm{CTA}}=H\sum_{i=1}^{B}S_i$ CTAs.

FOSCAR fits two CTAs on each SM~\citep{foscar2026code}, so the H200's 132 SMs give a wave capacity $W$ of 264 CTAs. With $N_{\mathrm{SM}}$ SMs and room for $c$ CTAs per SM, the capacity and wave count~\citep{nvidia2023gpubackground} are
\begin{equation}
W=N_{\mathrm{SM}}c,\qquad n_{\mathrm{wave}}=\left\lceil N_{\mathrm{CTA}}/W\right\rceil.
\label{eq:wave}
\end{equation}
Registers and shared memory limit $c$~\citep{nvidia2026cudabestpractices}. The rounding in Eq.~(\ref{eq:wave}), called wave quantization~\citep{nvidia2023matmulguide}, makes latency jump at wave boundaries.

\subsection{Effects of Split Count on Latency}\label{sec:where}

\begin{figure}[!t]
\centering
\includegraphics[width=\columnwidth]{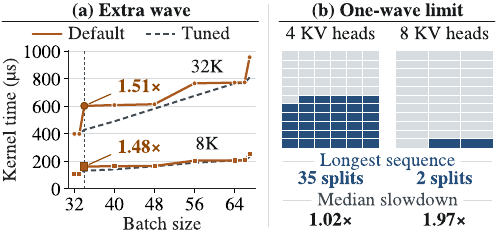}
\caption{Limitations of One-Wave Scheduling. (a) A 34th sequence adds eight CTAs and raises latency by about 50\%. (b) Blue tiles show the splits available to the longest sequence at $B=32$. Slowdown compares default and fastest measured splits on FOSCAR.}
\label{fig:breakdown}
\end{figure}

\paragraph{Partial-Wave Overhead.} In Figure~\ref{fig:breakdown}a, with eight KV heads, a batch of size 33 fills one wave. Increasing $B$ to 34 adds eight CTAs and raises latency by about 50\% at both 8K and 32K tokens. Waves can overlap, so Eq.~(\ref{eq:wave}) locates the jump but cannot predict its size. FOSCAR's Hopper model omits wave rounding~\citep{foscar2026code}.

\paragraph{Split Limits for Long Sequences.}\label{sec:capbg} In Figure~\ref{fig:breakdown}b, each split on Llama-3.1-8B needs eight CTAs. FOSCAR's 264 CTA slots hold 33 splits. At $B=32$, assigning one split to each of the other 31 leaves just two for the longest.
In general, $W$ CTA slots hold $\lfloor W/H\rfloor$ splits. When $BH\le W$, each of the other $B-1$ sequences needs at least one split. The maximum for the longest sequence is
\begin{equation}
S_{\max}=\lfloor W/H\rfloor-(B-1),\quad BH\le W.
\label{eq:cap}
\end{equation}
With four KV heads on Qwen2.5-7B at $B=32$, Eq.~(\ref{eq:cap}) gives $S_{\max}=35$ out of 66 available splits. If \mbox{$BH>W$}, the batch already spans multiple waves and FOSCAR leaves all sequences unsplit.
Relaxing this limit helps more with eight heads. In our sweep, the median ratio of default to best measured time rises from 1.02 with four heads to 1.97 with eight. At $B=32$ (36 mixed-length batches), tuning the split count alone raises FOSCAR's median effective KV bandwidth from 1.68 to 2.48\,TB/s.

\begin{figure*}[t]
\centering
\includegraphics[width=\textwidth]{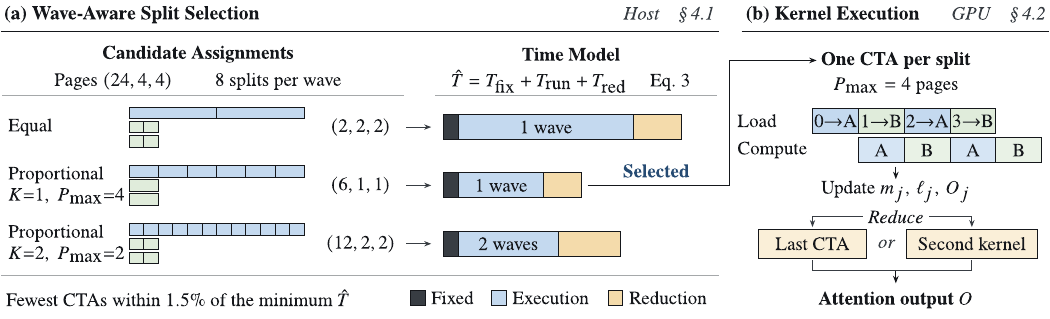}
\caption{WaveFit Architecture. (a) The host compares three assignments for the batch in Figure~\ref{fig:teaser} with one KV head and one warpgroup per CTA. Each segment is a split. Times are illustrative. (b) The CTA alternates between buffers A and B. The last CTA or a second kernel merges the partial outputs.}
\label{fig:arch}
\end{figure*}

\section{WaveFit Design}\label{sec:design}

Smaller thread blocks increase wave capacity. Wave-aware split selection distributes that capacity across sequences. In Figure~\ref{fig:arch}a, the host assigns six of eight splits to the long sequence and one to each short sequence. Splitting all three sequences again adds a wave and increases the reduction cost.

\subsection{Wave-Aware Split Selection}\label{sec:plan}

\paragraph{Candidate Split Assignments.} In Figure~\ref{fig:arch}a, WaveFit cuts the longest split from 12 pages to four in one wave. For sequences of $(24,4,4)$ pages, uniform split counts $(2,2,2)$ use six of eight slots. Proportional splits $(6,1,1)$ fill the wave.

Each candidate $\theta$ specifies the split policy $\pi$, the split counts $S_i$ and the number $g_{\mathrm{CTA}}$ of 128-thread warpgroups per CTA. WaveFit tests \emph{uniform split counts} with one or two warpgroups per CTA. It also tests \emph{proportional splits} with one warpgroup per CTA.

Capping pages per split gives longer sequences more splits. A tighter cap may add a wave. Each split uses $H$ CTAs, so a wave holds $\lfloor W/H\rfloor$ splits. WaveFit uses binary search to find the smallest integer page limit $P_{\max}\ge2$ that fits in $K$ waves. For a sequence of $P_i=\lceil L_i/128\rceil$ pages,
\begin{equation}
S_i=\left\lceil P_i/P_{\max}\right\rceil,\qquad
\textstyle\sum_{i=1}^{B} S_i\le K\left\lfloor W/H\right\rfloor .
\notag\end{equation}
In Figure~\ref{fig:arch}a, a three-page limit requires $8+2+2=12$ splits. Only eight fit per wave, so WaveFit chooses $P_{\max}=4$ for one wave. Two waves allow 16 two-page splits.

Each sequence needs at least one split, so $K_{\min}=\lceil B/\lfloor W/H\rfloor\rceil$. WaveFit tests budgets of 1, 2, 3, 4, 6, 8, 12 and 16 waves, plus 24 and 32 for mixed lengths. It skips infeasible budgets and duplicate assignments.

\paragraph{Execution Time Model.} WaveFit predicts latency from fixed overhead, CTA execution and reduction,
\begin{equation}
\begin{gathered}
\theta=((S_i)_{i=1}^B,g_{\mathrm{CTA}},\pi),\\
\hat{T}(\theta)=T_{\mathrm{fix}}(\theta)+T_{\mathrm{run}}(\theta)+T_{\mathrm{red}}(\theta).\end{gathered}
\label{eq:time}
\end{equation}
The fixed cost $T_{\mathrm{fix}}(\theta)$ depends on the GQA configuration, split policy and warpgroup count per CTA.

The blue bars in Figure~\ref{fig:arch}a show $T_{\mathrm{run}}$, the time until the last CTA finishes. One and two warpgroups per CTA give 528 and 264 slots per wave, respectively. For equal lengths, each simulated SM replaces a CTA as soon as it finishes. For mixed lengths, the model groups CTAs into waves, using input order for uniform split counts and decreasing longest split length for proportional splits. As warpgroups finish, the model allows the remaining warpgroups to run faster.

Waves can overlap. The model estimates the interval between wave starts from $\bar u+\beta(u_{\max}-\bar u)$, where $\bar u$ and $u_{\max}$ are the mean and maximum work per warpgroup in a full wave. All six fits give $\beta\approx 0$, so the estimate relies primarily on the mean workload. The model adjusts the processing rate for the number of warpgroups per SM in a partial final wave.

Unsplit sequences need no reduction. For split sequences, $T_{\mathrm{red}}$ in orange includes a base cost and terms linear in the counts of partial outputs and sequences requiring reduction. We fit the model once per GQA configuration using 120 batches. All experiments use this single set of coefficients and exclude the 720 calibration batches.

\paragraph{Split Selection Criterion.} WaveFit selects the assignment with the fewest CTAs among candidates within 1.5\% of the lowest predicted time. In Figure~\ref{fig:arch}a, the extra wave and reductions make two-page splits slower.

\begin{figure}[!ht]
\centering
\includegraphics[width=\columnwidth]{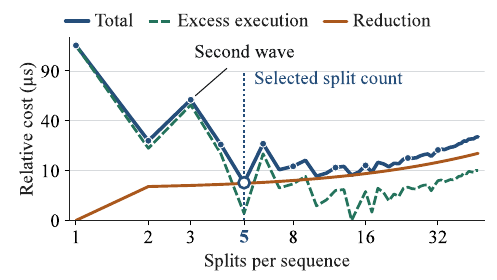}
\caption{Execution and Reduction Costs. The blue curve adds reduction time to execution time above its minimum for an equal-length batch with $B=23$. Dots mark predictions at 11 tested split counts with one warpgroup per CTA. The vertical axis uses a square-root scale.}
\label{fig:timemodel}
\end{figure}

Figure~\ref{fig:timemodel} shows how a second wave can reduce latency for 23 equal-length sequences with eight KV heads. Without splitting, only 184 of the 528 CTA slots are used. Latency is higher than this fraction suggests because each CTA still reads a whole sequence. Three splits push just 24 CTAs into a second wave. Five splits fill most of that wave and minimize both predicted and measured latency. Beyond five splits, the cost of merging more results outweighs the savings.

\begin{figure*}[t]
\centering
\includegraphics[width=\textwidth]{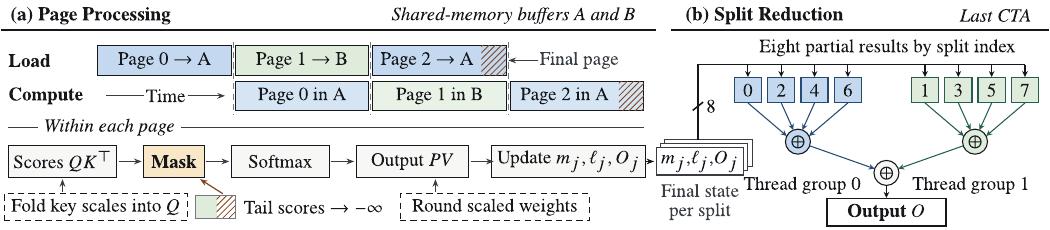}
\caption{Page Processing and Split Reduction. (a) Each CTA updates its state per page. Dashed steps apply only to INT8. (b) With four query heads per KV head, the last CTA merges even and odd splits. Each $\oplus$ rescales and adds its inputs.}
\label{fig:kernel}
\end{figure*}

\paragraph{Split Selection Accuracy.} Before variant selection, WaveFit chose the fastest measured candidate on 89 of 159 batches and came within 5\% on 156. Using a single version of the WaveFit kernel, we timed all 4,536 candidates on 159 batches ranging in size from 2 to 64. Of these, 30 had equal lengths and 129 had mixed lengths. The mixed-length set covered batch sizes 4--24 (114 batches) and 64 (15 batches). The model tended to overestimate latency (median predicted-to-measured ratio 1.16) but ranked candidates well (median within-batch Spearman correlation 0.97).

\paragraph{Scheduling Overhead.} The host replans only when page counts change (1--39\% of steps), overlapping planning with GPU execution. Model evaluation averages 0.4--4.7\,ms per change but totals at most 1.1\% of decode time. Host preparation and selection together average 0.24\,ms per step for WaveFit and 0.15\,ms for FOSCAR. The step times in Section~\ref{sec:step} include these host costs.

\subsection{Kernel Design with Smaller Thread Blocks}\label{sec:kern}

Using one warpgroup per CTA lets WaveFit run four FP16 CTAs per SM, doubling wave capacity from 264 to 528. The INT8 kernel and one FP16 variant fit five CTAs per SM. WaveFit keeps the selected budget $K$ and recomputes proportional split counts for these variants with $W=660$, avoiding a second search.

\paragraph{Page Processing.} In Figure~\ref{fig:arch}b, one thread uses the Tensor Memory Accelerator to load the next page while the warpgroup processes the current page. Keys share a scale $s$ and minimum $z$ per channel within a page. Values share them per token~\citep{liu2024kivi}. For token $t$ and channel $r$, the INT4 codes $\hat k$ and $\hat v$ give the approximations
\begin{equation}
k_{t,r}\approx s^{K}_{r}\,\hat{k}_{t,r}+z^{K}_{r},\qquad v_{t,r}\approx s^{V}_{t}\,\hat{v}_{t,r}+z^{V}_{t}.
\label{eq:quant}
\end{equation}
At $d=128$, scales and minima take eight of the 136 bytes per token per KV head. For query $q$, the FP16 kernel reconstructs each key $k_t$ to compute the score $a_t=q^\top k_t/\sqrt{d}$.

The INT8 kernel applies the shared key parameters to the query once per page,
\begin{equation}
a_t\approx\frac{1}{\sqrt{d}}\Big(\underbrace{\sum_{r}\big(q_r\,s^{K}_{r}\big)\hat{k}_{t,r}}_{\text{product on the codes}}+\underbrace{\sum_{r}q_r\,z^{K}_{r}}_{\text{one per page}}\Big),
\label{eq:score}
\end{equation}
so the product operates directly on key codes. Two 8-bit operand rows per query head limit this path to four query heads per KV head.

\paragraph{Low-Bit Value Processing.} For the tokens $\mathcal{T}_j$ in split $j$, the CTA tracks the maximum score $m_j$, weights $\tilde{p}_t=e^{a_t-m_j}$, their sum $\ell_j$ and the unnormalized partial output
\begin{equation}
\begin{aligned}
O_j&=\sum_{t\in\mathcal{T}_j}\tilde{p}_t\,v_t\\
&\approx\underbrace{\sum_{t\in\mathcal{T}_j}\big(\tilde{p}_t\,s^{V}_{t}\big)\,\hat{v}_t}_{\text{product on the codes}}+\underbrace{\Big(\sum_{t\in\mathcal{T}_j}\tilde{p}_t\,z^{V}_{t}\Big)(1,\ldots,1)^{\top}}_{\text{correction}}.
\end{aligned}
\label{eq:fold}
\end{equation}
Affine folding in Eq.~(\ref{eq:fold}) scales each weight once and shares the offset correction across output channels~\citep{zhuang2026foscar}. The INT8 path also rounds scaled weights to integers.
The CTA updates $m_j$, $\ell_j$ and $O_j$ on each page as in Figure~\ref{fig:kernel}a. Masking unused entries~\citep{foscar2026code} lets the same kernel handle a partial last page. On such batches, this saves a median 11\% of kernel time over keeping that page in BF16 as in KIVI.

\paragraph{Split Reduction.} To combine splits with different score maxima, the reduction rescales their partial outputs to a common maximum,
\begin{equation}
\begin{gathered}
\textstyle m=\max_j m_j,\quad (\ell,U)=\sum_j e^{m_j-m}(\ell_j,O_j),\\
\textstyle\bigoplus_j(m_j,\ell_j,O_j)=(m,\ell,U),\qquad O=U/\ell,\\
X\oplus Y=Y\oplus X,\quad (X\oplus Y)\oplus Z=X\oplus(Y\oplus Z).
\end{gathered}
\label{eq:merge}
\end{equation}
Here, $U$ is the unnormalized merged output, and $X$, $Y$, and $Z$ denote arbitrary reduction states. Associativity and commutativity make the result independent of the partition and merge order up to rounding~\citep{ye2025flashinfer}.

WaveFit can use programmatic dependent launch to reduce launch overhead for a separate merge kernel~\citep{nvidia2026cudagraphs} or let the last CTA merge the results~\citep{foscar2026code}. For \emph{in-place reduction}, each CTA writes its result, issues a memory fence and atomically increments a counter per sequence and KV head. In Figure~\ref{fig:kernel}b, two groups in the last CTA each merge four splits before combining their unnormalized outputs and normalizing once using Eq.~(\ref{eq:merge}).

\paragraph{Kernel Variant Selection.} The last CTA handles up to eight query rows per round. With many splits, a separate merge kernel can finish sooner by sharing the work across CTAs.
For proportional splits, WaveFit normally reduces in place for up to 40 rounds per sequence, using INT8 for up to four query heads per KV head and FP16 otherwise. For uniform split counts or longer reductions, WaveFit uses FP16 and launches a separate merge kernel.

With more than four query heads per KV head, the FP16 variant with five CTAs per SM can reduce in place at any round count. To avoid slowdowns on short splits, it requires at least 16 pages in the longest split.
At fixed split counts, choosing between four and five CTAs per SM gives a median $1.03\times$ speedup over the alternative. When selected, in-place reduction gives a median $1.05\times$ speedup over a separate merge kernel, and INT8 gives $1.06\times$ over FP16.

With the 40-round limit and 16-page threshold fixed, we tested 236 new mixed-length batches ($B=4$--$64$). On 30 batches, WaveFit ran slower than a baseline with four FP16 CTAs per SM and a separate merge kernel. Without the 40-round limit, the count nearly tripled to 87. Raising only the page threshold from 16 to 32 cut the count to 21 and the worst slowdown from 47\% to 10\%.

\section{Evaluation}\label{sec:method}

We measure how sequence length imbalance affects decode attention, isolate the gain from split selection, and test generation speed and quality in vLLM. We implement WaveFit's decode kernel in CuTe DSL and evaluate all kernels on a single NVIDIA H200 using 238 batches across six GQA configurations (1--8 KV heads, head dimension 128).

In the 144 equal-length batches, uniform split counts balance the work. We cover six context ranges (4K--128K tokens) and four ranges of batch size times KV head count, sampling each combination once per configuration on a logarithmic scale. The 94 mixed-length batches test how a few long sequences can delay completion. At batch sizes 32, 64 and 128, we sample requests with replacement from one of three Mooncake and SemiAnalysis traces~\citep{qin2025mooncake,semianalysis2026cc} and add a uniformly chosen decode position to each input length. For SemiAnalysis, input lengths are estimated from the number of 64-token KV blocks. The traces, configurations and batch sizes give 54 cases. For each, we draw up to 200 batches and keep the first two distinct ones with \mbox{$L_i\ge128$} and \mbox{$H\sum_i L_i\le64{,}350{,}000$}. SemiAnalysis requests are long, so seven of its large-batch cases never fit, leaving 47 cases and 94 batches. After fixing the design, we drew a separate validation set of 58 mixed-length batches, 30 at batch size 64 and 28 at batch size 128.

We test each baseline's fastest available mode with its default split policy. For each batch, FOSCAR's \emph{Default} is the faster of its eager and CUDA graph plans. Tuned FOSCAR (\emph{Best measured}) uses the lowest valid latency across both plans and 15 fixed split counts (1--6, 8, 12, 16, 24, 32, 48, 64, 96 and 128). For tuned Zhang FP4, we try 12 split counts from 1 to 64 in each of its four modes and keep the fastest. We take FA3~\citep{shah2024flashattention} from vLLM 0.28, XQA FP8~\citep{nvidia2026tensorrtllmattention} from FlashInfer 0.6.16.post3 and 0.7.0.post1, NVFP4 from FlashInfer 0.7.0.post1~\citep{ye2025flashinfer}, and Zhang FP4 from its public code~\citep{zhang2026code}. Single-layer latency is the median of 30 CUDA graph replays with L2 flushes and randomized kernel order (median interquartile range 0.7--2.0\%). For energy per call, we divide the change in NVML's total energy counter~\citep{nvidia2026nvml} over at least one second of repeated execution by the call count.

\subsection{Kernel Performance}\label{sec:kernel}

\begin{figure}[!ht]
\centering
\includegraphics[width=\columnwidth]{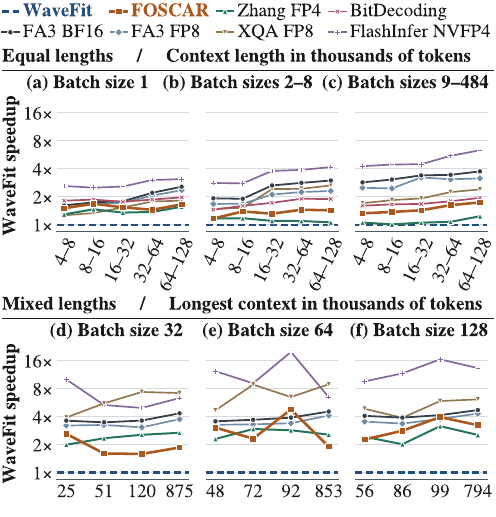}
\caption{Decode Attention Speedup Across Workloads. Median speedups above $1\times$ favor WaveFit over each default baseline. Panels (a)--(c) group by context length. Panels (d)--(f) group by longest sequence length. Ticks show quartile medians in thousands of tokens.}
\label{fig:kernelbars}
\end{figure}

WaveFit is fastest on all 94 mixed-length batches, with a median speedup over FOSCAR of $2.87\times$ compared with $1.42\times$ on equal lengths. We divide each baseline's latency by WaveFit's on the same batch and report the median by workload in Table~\ref{tab:cap} and by batch size and context length in Figure~\ref{fig:kernelbars}.

As more sequences occupy slots in the first wave, FOSCAR has less room to split the longest sequence. WaveFit's median speedup over FOSCAR consequently grows from $2.04\times$ at batch size 32 to about $3.1\times$ at sizes 64 and 128. The gain does not increase monotonically with the length of the longest sequence. At batch size 64, the median speedup peaks at $4.78\times$ in the third quartile and drops to $1.91\times$ in the fourth (Figure~\ref{fig:kernelbars}e).

Across the 94 mixed-length batches, FOSCAR achieves a median speedup of $1.46\times$ over FA3 BF16 but runs slower on 16 batches. WaveFit reaches $3.90\times$, close to the $3.76\times$ expected from the reduction in KV traffic at equal bandwidth. The shorter runtime also reduces energy per call on all 94 batches relative to FOSCAR, despite higher power on 93 of them. Median energy savings reach 39\% over FOSCAR and 71\% over FA3 BF16.

WaveFit is faster than default Zhang FP4 on 124 of 144 equal-length batches (median speedup $1.12\times$). Of the other 20, 18 have $B\ge9$. WaveFit achieves a median $1.77\times$ speedup over BitDecoding, which supports only equal lengths.

\begin{table}[!ht]
\centering\small
\setlength{\tabcolsep}{2pt}

\newcommand{\poolval}[1]{\textcolor{black}{\textbf{#1$\boldsymbol{\times}$}}}
\newcommand{\foscarRows}{%
\wavefitband\enspace\textbf{Equal lengths} & \textbf{144} & \poolval{1.42} & \poolval{1.36} \\
\quad 1 & 19 & 1.55$\times$ & 1.52$\times$ \\
\quad 2--8 & 44 & 1.38$\times$ & 1.37$\times$ \\
\quad 9--484 & 81 & 1.47$\times$ & 1.35$\times$ \\
\midrule
\wavefitband\enspace\textbf{Mixed lengths} & \textbf{94} & \poolval{2.87} & \poolval{1.61} \\
\quad 32 & 36 & 2.04$\times$ & 1.53$\times$ \\
\quad 64 & 30 & 3.11$\times$ & 1.64$\times$ \\
\quad 128 & 28 & 3.09$\times$ & 1.66$\times$ \\
}
\renewcommand{\arraystretch}{1.08}
\begin{tabular*}{\columnwidth}{@{\extracolsep{\fill}}lccc@{}}
\toprule
\multicolumn{2}{c}{\textbf{Workload}} & \multicolumn{2}{c}{\textbf{FOSCAR split policy}} \\
\cmidrule(r){1-2}\cmidrule(l){3-4}
Batch size ($B$) & Batches & Default & Best measured \\
\midrule
\foscarRows
\bottomrule
\end{tabular*}
\caption{Median WaveFit Speedup over FOSCAR.}
\label{tab:workloads}
\end{table}

Tuning FOSCAR per batch reduces WaveFit's median speedup from $2.87\times$ to $1.61\times$ on mixed lengths but only from $1.42\times$ to $1.36\times$ on equal lengths (Table~\ref{tab:workloads}).

Tuning Zhang FP4 cuts the median speedup from $2.43\times$ to $1.24\times$ on mixed lengths but WaveFit leads on all 94 mixed-length and 118 of 144 equal-length batches.

On the same 94 mixed-length batches, we compare each kernel's output with FP64 attention computed from the original queries and the KV values decoded from its cache. With default splits, median relative $L_2$ error is 0.25\% for WaveFit and 5.67\% for Zhang FP4.

WaveFit's advantage also grows with batch size on the mixed-length workloads from Section~\ref{sec:plan}. Median speedup over default FOSCAR rises from $1.48\times$ at batch sizes 4--24 to $2.28\times$ at batch size 64. On the 58 validation batches, the median reaches $2.91\times$ at batch size 64 and $3.04\times$ at batch size 128. WaveFit outperforms tuned FOSCAR on all 58.

\begin{figure}[!ht]
\centering
\includegraphics[width=\columnwidth]{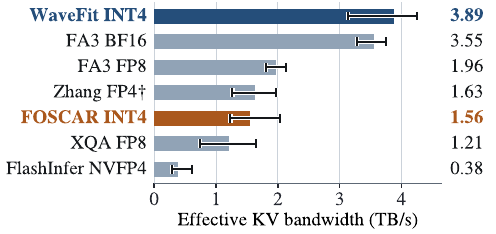}
\caption{Effective KV Bandwidth. Bars show medians across the 94 mixed-length batches. Whiskers span the 25th to 75th percentiles. $^{\dagger}$Its fastest mode converts queries to FP8.}
\label{fig:bandwidth}
\end{figure}

At equal bandwidth, WaveFit would gain $1.12\times$ over FOSCAR (136 vs.\ 152 bytes per token per KV head). On the 94 mixed-length batches, median effective KV bandwidth is 3.89\,TB/s for WaveFit (81\% of the H200's 4.8\,TB/s peak, \citealt{nvidia2026h200}) and 1.56\,TB/s for FOSCAR (Figure~\ref{fig:bandwidth}).

\subsection{Ablation Study}\label{sec:src}

\begin{figure}[!ht]
\centering
\includegraphics[width=\columnwidth]{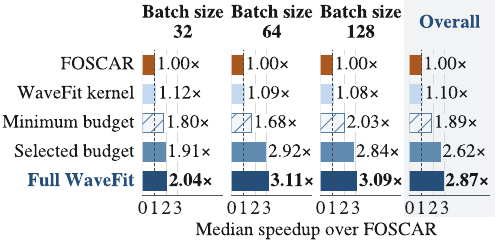}
\caption{Kernel and Split Selection Ablation. Each row adds one optimization. Overall gives the median speedup over default FOSCAR across all 94 mixed-length batches. Hatched bars show estimates from paired runs.}
\label{tab:decomp}
\end{figure}

Wave-aware split selection accounts for most of the gain in Figure~\ref{tab:decomp}. FOSCAR's splits underuse the extra capacity of smaller thread blocks. The kernel alone gives a median $1.10\times$ speedup and slows down 27 of 94 mixed-length batches. Allocating splits in proportion to sequence length at the minimum wave budget raises the measured speedup to $1.85\times$. The corresponding $1.89\times$ estimate in Figure~\ref{tab:decomp} uses paired runs on the 68 batches where the two budgets give different splits. Allowing the time model to choose the wave budget raises cumulative speedup to $2.62\times$, and kernel variant selection brings it to $2.87\times$. These gains depend on this order.

We compare the time model with two simpler rules. One keeps proportional splits at $K_{\min}$ to avoid extra waves. The other minimizes the longest split length times the wave count, ignoring reduction costs. On the kernel and 159 batches in Section~\ref{sec:plan}, both match WaveFit at the median but take up to $2.59\times$ and $1.46\times$ as long, respectively. Figure~\ref{fig:timemodel} illustrates why the rules diverge. The first chooses one wave and the second chooses 13 waves, whereas WaveFit finishes sooner with five splits per sequence across two waves.

To isolate the effect of rounding the wave count, we scale $T_{\mathrm{run}}$ by the ratio of $N_{\mathrm{CTA}}/W$ to the rounded wave count in Eq.~(\ref{eq:wave}). Fixed and reduction costs remain unchanged. For the batch in Figure~\ref{fig:timemodel}, this changes the choice from five splits per sequence to one and increases measured latency by 57\%. The reference for each batch is the fastest measured candidate in an expanded set that includes the candidates in Section~\ref{sec:plan}. With rounding, the share of batches exceeding this latency by more than 5\% falls from 60.4\% (96/159) to 3.1\% (5/159).

For the arithmetic ablation, we use 122 batches with uniform split counts (116 equal-length and six mixed-length) and keep the splits fixed. Removing dequantization saves a median 2.9\% of WaveFit's time and removing matrix products saves 7.3\%. These savings overlap.

\subsection{vLLM Performance}\label{sec:step}

To measure how much of the kernel speedup carries over to generation, we run Qwen2.5-7B-Instruct-1M~\citep{yang2025qwen25} (28 layers, four KV heads) and Llama-3.1-8B-Instruct~\citep{grattafiori2024llama} (32 layers, eight KV heads) in vLLM 0.28 with CUDA graphs, disabling chunked prefill and prefix caching. We added FOSCAR to vLLM ourselves. To check that this does not slow it down, we time its attention in vLLM and standalone. On each of 22 batches, the median time is at most 1\% longer in vLLM. We time matched batches, including KV writes and split selection on the host.

\begin{figure}[!ht]
\centering
\includegraphics[width=\columnwidth]{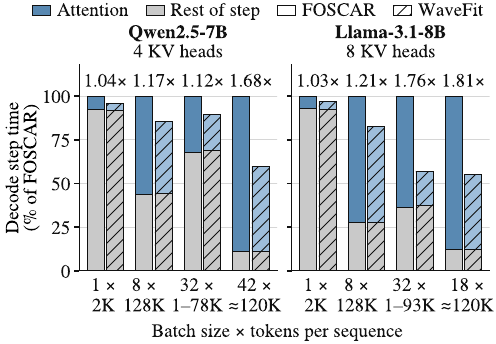}
\caption{Decode Latency in vLLM. Bars show step time relative to FOSCAR on matched batches. Labels give WaveFit's speedup. At $B=32$, we report medians over eight mixed-length batches per model.}
\label{tab:stepan}
\end{figure}

\paragraph{Decode Latency.} Attention's share of step time limits the speedup in Figure~\ref{tab:stepan}~\citep{amdahl1967validity}. At $B=1$ with a 2K-token context, attention takes less than 10\% of FOSCAR's step time, so WaveFit speeds up the step by only $1.03$--$1.04\times$. When sequences of about 120K tokens fill FOSCAR's cache, attention takes nearly 90\% of the step. WaveFit then speeds up the step by $1.68$--$1.81\times$.

For mixed lengths at batch size 32, WaveFit achieves a median step speedup of $1.12\times$ on Qwen and $1.76\times$ on Llama. Two factors explain the larger gain on Llama. Attention accounts for nearly twice the share of FOSCAR's step time, and WaveFit also achieves a larger speedup for attention itself. FOSCAR's one-wave limit is more restrictive on Llama because each split needs twice as many CTAs as on Qwen (Figure~\ref{fig:breakdown}b). WaveFit fits more splits per wave and can use additional waves. On the same eight Llama batches, using FOSCAR's splits with WaveFit's kernel increases step time by 86\% at the median.

\begin{figure}[!ht]
\centering
\includegraphics[width=\columnwidth]{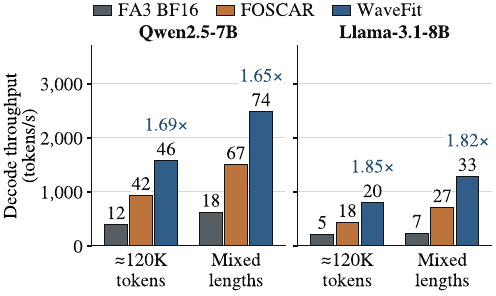}
\caption{Decode Throughput with an 80\,GiB KV Cache. Black labels give batch sizes and blue labels show WaveFit's speedup over FOSCAR.}
\label{tab:fill}
\end{figure}

\paragraph{Throughput at Fixed Cache Capacity.} With an 80\,GiB KV cache, each backend serves the largest batch that fits without preemption. WaveFit generates $1.65$--$1.85\times$ as many tokens per second as FOSCAR across both models and length distributions in Figure~\ref{tab:fill}.

Each sequence generates one token per step. In all four settings, faster steps contribute more to the throughput gain over FOSCAR than the increase in batch size. On Llama with about 120K tokens per sequence, WaveFit holds 20 sequences in the same cache that holds 18 for FOSCAR. WaveFit stores 136 bytes per token per KV head, compared with 152 for FOSCAR. Even with the larger batch, WaveFit cuts step time from 41.8 to 25.0\,ms, raising throughput from 431 to 799 tokens per second. Across both models and both length distributions, WaveFit uses 30--39\% less GPU energy per generated token than FOSCAR.

Most of the gain over FA3 BF16 comes from capacity. WaveFit holds roughly four times as many sequences in the same cache while completing a similar number of steps per second. Its throughput is $3.7$--$5.4\times$ that of FA3 BF16.

\subsection{Task Accuracy}\label{sec:acc}

To assess whether faster decoding affects model quality, we compare WaveFit with FA3 BF16 in vLLM. On both Qwen and Llama, GSM8K~\citep{cobbe2021gsm8k} accuracy changes by less than one point and WikiText-2 perplexity~\citep{merity2016pointer} rises by less than 1\%. The largest drop in Table~\ref{tab:quality} occurs on MATH-500~\citep{hendrycks2021math,lightman2023verify}. WaveFit averages 0.08 points above FA3 BF16 on Qwen over five runs and 2.53 points below it on Llama over three runs. The 95\% confidence interval for Llama spans $-6.07$ to $+0.93$ points. It includes zero but also allows a loss of about six points.

\begin{table}[!ht]
\centering\small
\setlength{\tabcolsep}{0.96pt}
\renewcommand{\arraystretch}{1.10}
\begin{tabular*}{\columnwidth}{@{\extracolsep{\fill}}lr>{\columncolor{oursbg}[1pt][1pt]}rr@{\enspace}r>{\columncolor{oursbg}[1pt][1pt]}rr@{}}
\toprule
& \multicolumn{3}{c}{\textbf{Qwen2.5-7B}} & \multicolumn{3}{c}{\textbf{Llama-3.1-8B}} \\
\cmidrule(lr){2-4}\cmidrule(l){5-7}
Task & BF16 & WaveFit & \multicolumn{1}{c}{$\Delta$} & BF16 & WaveFit & \multicolumn{1}{c@{}}{$\Delta$} \\
\midrule
GSM8K\,$\uparrow$ & 90.90 & 90.22 & $-0.68$ & 85.97 & 85.97 & $0.00$ \\
MATH-500\,$\uparrow$ & 72.08 & 72.16 & $+0.08$ & 48.60 & 46.07 & $-2.53$ \\
LongBench F1\,$\uparrow$ & 42.47 & 42.50 & $+0.03$ & 41.40 & 41.39 & $-0.02$ \\
Needle retrieval\,$\uparrow$ & 74.91 & 73.91 & $-1.01$ & 78.38 & 77.55 & $-0.82$ \\
RULER 120K\,$\uparrow$ & 98.40 & 98.20 & $-0.20$ & 91.00 & 90.60 & $-0.40$ \\
\midrule
WikiText-2\,$\downarrow$ & 6.561 & 6.582 & $+0.32\%$ & 6.184 & 6.226 & $+0.68\%$ \\
\bottomrule
\end{tabular*}
\caption{Task Accuracy and Perplexity. $\Delta$ is WaveFit minus FA3 BF16 in vLLM before rounding, in points for scores ($\uparrow$) and percent for perplexity ($\downarrow$).}
\label{tab:quality}
\end{table}

For contexts up to 32K~tokens, LongBench~\citep{bai2024longbench} scores differ by at most 0.03 F1 points across 300 questions from six QA tasks. On needle retrieval, WaveFit trails by about one point over 330 examples on Qwen and 270 on Llama. For both models, the 95\% confidence interval for this gap includes zero but allows a loss of about 2.5 points.

At 120K~tokens, a single RULER~\citep{hsieh2024ruler} task exercises multi-wave execution on both models. WaveFit uses the FP16 kernel on Qwen and the INT8 kernel on Llama. Over 500 problems per model, WaveFit's accuracy is 0.2 points below FA3 BF16 on Qwen and 0.4 on Llama.

\section{Limitations and Conclusion}\label{sec:limits}

\paragraph{Limitations.} The current WaveFit kernel requires NVIDIA's Hopper architecture. The time model uses the H200's wave capacity and separate timing coefficients for each of six GQA configurations. Porting WaveFit to a different GPU may require recalibrating the execution time model.

\paragraph{Conclusion.} In mixed-length batches, a few long sequences can limit the benefit of a 4-bit KV cache. WaveFit doubles wave capacity with smaller thread blocks. Its wave-aware split selection weighs parallelism against the cost of extra waves and reductions. The time model reliably identifies efficient split configurations across batches of varying sizes and sequence lengths.
On large mixed-length batches, WaveFit achieves a median $2.87\times$ kernel speedup over FOSCAR and a median effective KV bandwidth of 3.89\,TB/s. In vLLM, throughput reaches $1.65$--$1.85\times$ FOSCAR's when long contexts fill the cache. Future work could use a small set of profiling measurements to select thread block sizes and calibrate the model on new GPUs.

\renewcommand{\bibfont}{\small}
\setlength{\bibsep}{2pt plus 0.5pt minus 0.5pt}
\bibliographystyle{aaai2027}
\bibliography{refs_en}

\end{document}